\documentclass{article} 
\usepackage{iclr2027_conference,times}

\usepackage{amsmath,amsfonts,bm}

\def\eqref#1{equation~\ref{#1}}

\def\1{\bm{1}}

\DeclareMathAlphabet{\mathsfit}{\encodingdefault}{\sfdefault}{m}{sl}
\SetMathAlphabet{\mathsfit}{bold}{\encodingdefault}{\sfdefault}{bx}{n}

\usepackage{hyperref}
\usepackage{url}
\usepackage{mathptmx}
\usepackage{amsmath}
\usepackage{algorithm}
\usepackage{algorithmicx}
\usepackage{algpseudocode}
\usepackage{amsfonts}
\usepackage{newfloat}
\usepackage{listings}
\usepackage{graphicx}
\usepackage{booktabs}
\usepackage{multirow}
\usepackage{subcaption}

\title{Min-CAM: Minimal Spatially and Spectrally Sufficient Explanations Using \\Classifier Activation Matching}

\author{P. Suhail, Ashish Prasad, Dawar Jyoti Deka, Amit Sethi \\
Department of Electrical Engineering\\
IIT Bombay\\
\texttt{psuhail@iitb.ac.in} \\
}

\iclrfinalcopy 
\begin{document}

\maketitle

\begin{abstract}
Vision models often learn multiple decision rules for a given input, and in many cases their predictions can be sustained by only a very small subset of the available evidence. In this paper, we introduce \textbf{Min-CAM}, a post-hoc framework that formulates explanation generation as a \textbf{constrained inverse problem}: given an observed image and a frozen classifier, it seeks the smallest input-supported evidence that preserves the model's decision and internal computation, while suppressing distracting information. We formulate Min-CAM in two complementary representation domains: the \textbf{spatial domain}, where it identifies minimal sufficient pixel subsets, and the \textbf{spectral domain}, where it identifies minimal sufficient Fourier components. On a balanced 2,000-image subset of ILSVRC2012, Min-CAM retains on average only \textbf{3.90\%} of the spatial evidence and \textbf{3.95\%} of the spectral evidence across the evaluated model categories. Compared with the prior state-of-the-art sufficient-explanation method DD-CAM, spatial Min-CAM reduces retained evidence by \textbf{81.5\%} on average and reduces Average Drop from \textbf{0.1278 to 0.0050}, a \textbf{96.1\% reduction}. Spectral Min-CAM further reduces Average Drop to \textbf{0.0011}, a \textbf{99.1\% reduction}, while increasing Average Drop in Deletion from \textbf{0.4424 to 0.7779}, a \textbf{75.8\% increase} in the necessity-oriented deletion score. We further introduce a \textbf{joint spectral--spatial} formulation that minimizes evidence across both domains simultaneously. On shape--texture cue-conflict images, the joint explanations reveal architecture-dependent sufficient representations, with \textbf{ViT-B/16} preserving its decisions using substantially less spatial and spectral evidence than \textbf{ResNet-18} while maintaining comparable or better fidelity. Overall, the results show that minimal sufficient evidence is both representation- and architecture-dependent.
\end{abstract}

\section{Introduction}
\label{sec:intro}
Deep neural networks have become highly effective visual decision systems, yet the evidence underlying an individual prediction often remains difficult to interpret. Modern classifiers can exploit many combinations of shape, texture, color, frequency, context, and background cues, and different subsets of these cues may independently support the same output. Knowing \emph{what} a network predicts therefore reveals little about \emph{which evidence was sufficient} for that prediction.

This motivates a direct view of visual explanation: rather than asking only which parts of an image are salient, we ask \emph{what is the smallest subset of the observed evidence that is sufficient to sustain the model's decision?} Such \emph{minimal sufficient evidence} provides a compact description of the decision rule available to the classifier and can expose reliance on small textures, boundaries, background patterns, or other unexpected cues. Sufficiency need not imply uniqueness or necessity: multiple compact subsets may independently sustain the same prediction. We therefore evaluate whether retained evidence preserves classifier behavior and whether deleting it causes substantial prediction degradation.

Most visual explanation methods operate in the spatial domain and therefore primarily describe \emph{where} relevant information occurs. However, image classifiers are also sensitive to spectral structure, including low-frequency organization, edges, repetitive textures, and fine-scale patterns. Spatially compact evidence may still require a broad range of frequencies, while spectrally compact evidence may be distributed across the image. Restricting explanation to pixel space therefore provides only one view of the model's decision rule.

In this work, we introduce \textbf{Min-CAM}, a post-hoc framework for identifying minimal sufficient evidence through \textbf{Classifier Activation Matching}. We cast explanation generation as a \textbf{constrained inverse problem}: given an observed image $x$ and a frozen classifier $f$, Min-CAM seeks the smallest input-supported evidence that preserves the model's decision and internal computation while suppressing distracting information. The solution is conditioned jointly on the input and classifier behavior, and directly optimizes a sparse binary mask while preserving the target prediction, predictive distribution, and intermediate network activations.

In \textbf{Spatial Min-CAM}, the mask directly selects image pixels, whereas in \textbf{Spectral Min-CAM}, it selects Fourier coefficients while preserving their original complex values and reconstructing the retained evidence through the inverse transform. Matching intermediate activations across multiple layers constrains the retained evidence to induce a computation similar to that of the original input, while sparsity and binarization drive the explanation toward compact support. We further introduce a \textbf{joint spectral--spatial} formulation that minimizes evidence in both domains simultaneously, enabling us to study how sufficient evidence is distributed across representation spaces and differs across model architectures.

We evaluate Min-CAM on a balanced 2,000-image subset of the ILSVRC2012 validation set across convolutional and transformer model categories. Spatial Min-CAM retains only \textbf{3.90\%} of the input on average, while Spectral Min-CAM retains \textbf{3.95\%} of the Fourier coefficients. Relative to prior state-of-the-art DD-CAM, the spatial formulation reduces retained evidence by \textbf{81.5\%} and lowers Average Drop from \textbf{0.1278 to 0.0050}, a \textbf{96.1\% reduction}. It also increases the fraction of explanations whose prediction confidence exceeds that of the original image from \textbf{0.4598 to 0.7868}, a \textbf{71.1\% increase}. The spectral formulation reduces Average Drop to \textbf{0.0011}, a \textbf{99.1\% reduction}, and raises the confidence-improvement rate to \textbf{0.8728}, an \textbf{89.8\% increase}. Deleting the selected spectral evidence raises Average Drop in Deletion from \textbf{0.4424} to \textbf{0.7779}, a \textbf{75.8\% increase}, indicating that these compact spectral subsets are highly sufficient when retained and strongly decision-critical when removed. Finally, joint spectral--spatial Min-CAM on shape--texture cue-conflict images reveals architecture-dependent evidence usage: ViT-B/16 preserves its decisions with substantially less spatial and spectral support than ResNet-18 while maintaining comparable or better fidelity. Together, these results show that minimal sufficient evidence depends on both the representation domain and the architecture being explained.

Our main contributions are:
\begin{itemize}
    \item We introduce \textbf{Min-CAM}, which formulates visual explanation as a \textbf{constrained inverse problem} and identifies compact input-supported evidence that preserves the prediction, output distribution, and internal computation of a frozen classifier.

    \item We instantiate Min-CAM in complementary \textbf{spatial} and \textbf{spectral} domains and show strong dataset-scale minimality and sufficiency, including an \textbf{81.5\%} average reduction in retained spatial evidence relative to prior state-of-the-art DD-CAM, substantially lower Average Drop, and strong deletion-based evidence of decision criticality in the spectral domain.

    \item We introduce a \textbf{joint spectral--spatial} formulation and use it to analyze architecture-dependent sufficient representations on shape--texture cue-conflict images, revealing that ViT-B/16 preserves its decisions with substantially less retained evidence than ResNet-18.
\end{itemize}

\section{Related Work}
\label{sec:related}

Visual explanation spans model inversion, attribution, perturbation analysis, sufficient-subset reasoning, transform-domain explanations, and explanation evaluation. Our work is most closely related to methods that seek compact evidence sufficient to preserve classifier behavior.

\subsection{Model Inversion-Based Interpretation}

Model inversion seeks inputs that reproduce particular outputs or internal activations. Early gradient-based approaches visualized learned representations and decision boundaries~\cite{KINDERMANN1990277,784232,SAAD200778}, followed by evolutionary and constrained optimization methods~\cite{Wong2017NeuralNI}. Smoothness regularization and generative priors later improved reconstruction quality~\cite{mahendran2015understanding,yosinski2015understanding,mordvintsev2015inceptionism,nguyen2016synthesizing,nguyen2017plug}, while recent work considers smoother surrogates and constraint-based inversion~\cite{liu2022landscapelearningneuralnetwork,suhail2024networkcnn,suhail2024network}. These methods generally synthesize inputs that satisfy a target network response and may depart substantially from the observed image. In contrast, we constrain the search to evidence already present in the given input.

\subsection{Feature Attribution and Class Activation Maps}

Input-level explanation methods assign relevance to features responsible for individual predictions~\cite{ALI2023101805,hsieh2024comprehensiveguideexplainableai,Gilpin2018ExplainingEA}. Model-agnostic approaches include LIME~\cite{10022096}, Anchors~\cite{Ribeiro_Singh_Guestrin_2018}, and SHAP~\cite{lundberg2017shap}, with attention- and concept-based methods providing complementary interpretations~\cite{10.1007/978-3-031-92648-8_17}.

For image classifiers, CAM~\cite{zhou2016cam} and Grad-CAM~\cite{Selvaraju_2019,selvaraju2017gradcam} localize class-relevant regions, with extensions including Grad-CAM++~\cite{chattopadhyay2018gradcampp}, XGrad-CAM~\cite{fu2020xgradcam}, LayerCAM~\cite{jiang2021layercam}, Score-CAM~\cite{wang2020scorecam}, Ablation-CAM~\cite{desai2020ablationcam}, and Recipro-CAM~\cite{byun2022reciprocam}. Transformer explanations similarly propagate relevance through attention blocks~\cite{chefer2021transformer} or adapt CAM-style reasoning to patch tokens~\cite{byun2023vitreciprocam}. Recent approaches, such as EXP-CAM~\cite{suhail2025expcamexplanationgenerationcircuit}, go beyond conventional feature attribution by generating minimal, faithful explanations through activation alignment and compactness constraints. Later, Med-CAM~\cite{suhail2026medcamminimalevidenceexplaining}, further investigates minimal evidence generation for medical decision-making, emphasizing spatially precise explanations that preserve model predictions.

\subsection{Perturbation-Based Explanations}

Perturbation methods assess faithfulness by modifying the input and measuring the model response. Meaningful Perturbations learns a deletion mask that suppresses the target prediction~\cite{fong2017meaningful}; RISE estimates importance using random masks~\cite{petsiuk2018rise}; and Extremal Perturbations searches for fixed-area regions that maximally preserve or alter the target score~\cite{fong2019extremal}. These methods connect explanations to observable prediction changes, but typically optimize relevance, deletion sensitivity, or preservation of a single output score. Our objective additionally preserves the predicted class, predictive distribution, and intermediate representations while minimizing retained support.

\subsection{Minimal and Sufficient Explanations}

Sufficient Input Subsets identify observed feature subsets whose values alone preserve a model prediction~\cite{carter2019sis}. Later work demonstrated \emph{overinterpretation}, where accurate classifiers can remain confident using extremely small and unintuitive subsets~\cite{carter2021overinterpretation}. Abductive explanation methods provide sufficient conditions with formal minimality guarantees under suitable assumptions~\cite{ignatiev2018abductionbasedexplanationsmachinelearning}. These works motivate explanation through decision-preserving evidence and distinguish a sufficient subset from a globally minimum one, since multiple sufficient explanations may coexist.

DD-CAM~\cite{khadka2026ddcam} applies delta debugging to internal feature maps or transformer tokens and returns a 1-minimal sufficient subset, where removing any selected unit changes the prediction. This does not guarantee globally minimum cardinality, and the selected internal units are subsequently converted into a saliency map. Our formulation instead optimizes evidence directly in the input, making compactness measurable as retained pixels or Fourier coefficients while also preserving predictive and internal behavior.

\subsection{Transform- and Spectral-Domain Explanations}

Most explanations operate in pixel space and mainly characterize \emph{where} relevant evidence occurs. Transform-domain methods expose information represented through scale, orientation, texture, or frequency. CartoonX applies rate--distortion explanation in the wavelet domain~\cite{kolek2022cartoonx}, while ShearletX uses a multiscale directional shearlet representation~\cite{kolek2023shearletx}. These works show that explanation structure can change substantially across representation domains. We study the same question through minimal sufficiency, directly minimizing retained Fourier coefficients and jointly optimizing spectral and spatial evidence.

\begin{figure*}[t]
    \centering
    \includegraphics[width=1\textwidth]{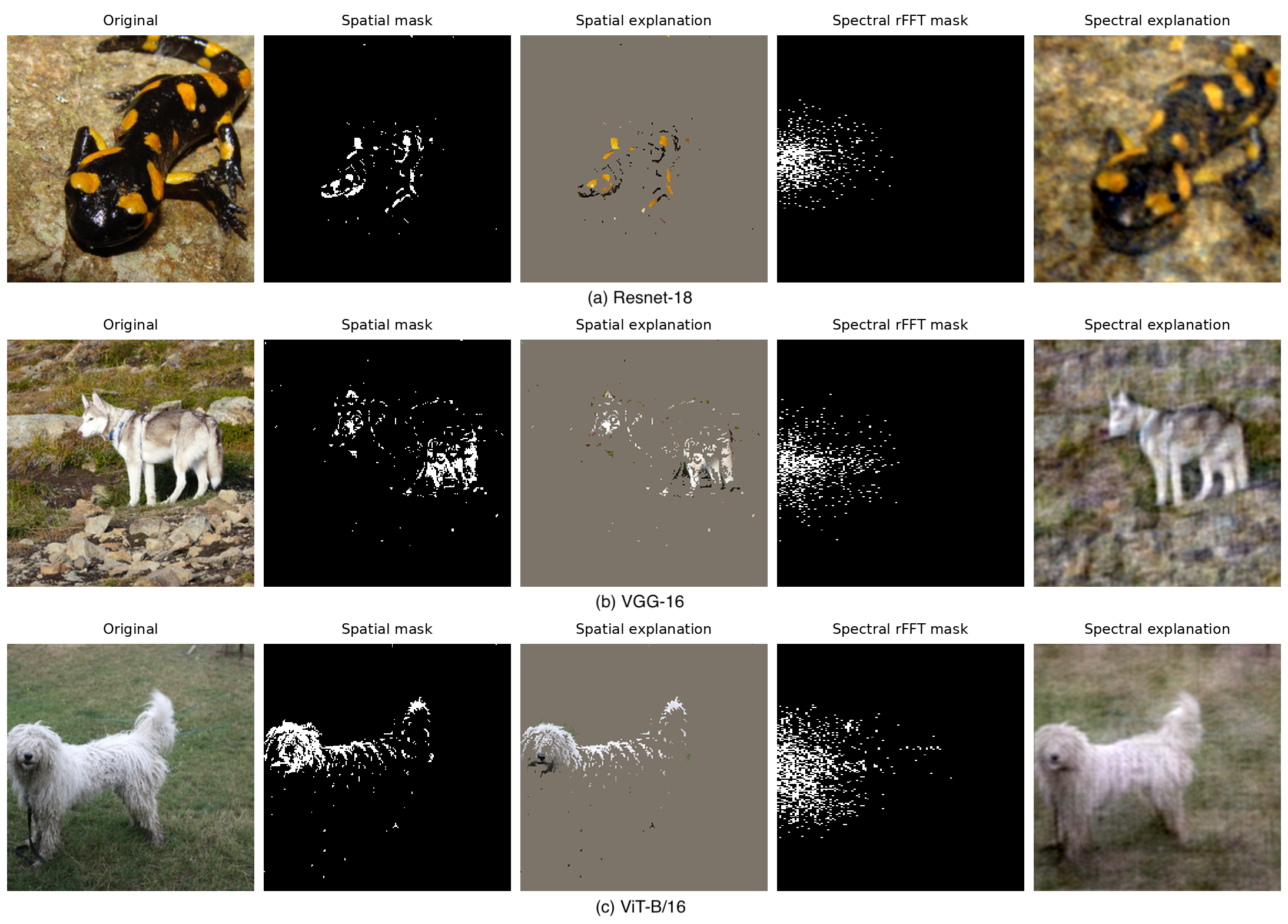}
    \caption{\textbf{Qualitative Min-CAM explanations across architectures.}
    Representative spatial and spectral minimal sufficient evidence for ResNet-18, VGG-16, and ViT-B/16.}
    \label{fig:mincam_examples}
\end{figure*}

\subsection{Evaluation of Explanations}
Explanation quality is assessed using prediction fidelity, sparsity, stability, localization, and perturbation sensitivity~\cite{electronics10050593}. For sufficiency, retention and deletion provide complementary views: retained evidence should sustain the prediction, while removing selected evidence should disrupt it. We  evaluate compactness together with prediction preservation, deletion behavior, and explanation consistency. Compact explanations are also useful for interactive debugging, where explanatory feedback can expose shortcuts and guide model refinement~\cite{teso2022leveragingexplanationsinteractivemachine}. Min-CAM connects these directions through a constrained inverse formulation that optimizes directly for input-supported evidence while preserving classifier output and internal computation.

\section{Methodology}
\label{sec:method}
Min-CAM seeks compact input-supported evidence that preserves the behavior of a frozen classifier. We formulate this as a constrained inverse problem and instantiate it in the spatial and spectral domains. We then jointly optimize both representations to study how sufficient evidence is distributed across them.

\subsection{Minimal Sufficient Evidence}
\label{sec:inverse}

Let $f:\mathcal{X}\!\rightarrow\!\mathbb{R}^{C}$ be a frozen classifier and $\mathbf{x}\in\mathbb{R}^{3\times H\times W}$ an observed image. We denote
$\mathbf{p}_{x}=\operatorname{softmax}(f(\mathbf{x}))$ and
$y=\arg\max_c\mathbf{p}_{x}(c)$.
For selected layers $\mathcal{L}$, $\phi_{\ell}(\mathbf{x})$ denotes the activation at layer $\ell$.

For a representation domain $\mathcal{D}$, let $\mathbf{M}_{\mathcal{D}}$ be an evidence mask and
$\mathbf{e}_{\mathcal{D}}=g_{\mathcal{D}}(\mathbf{x},\mathbf{M}_{\mathcal{D}})$ the corresponding explanation. We seek a mask such that there exists
$\mathbf{M}_{\mathcal{D}}\in\{0,1\}^{N_{\mathcal{D}}}$ satisfying
\begin{align}
\arg\max_c f(\mathbf{e}_{\mathcal{D}})_c &= y, \nonumber\\
D_{\mathrm{KL}}(\mathbf{p}_x\|\mathbf{p}_e) &\leq \epsilon_o, \nonumber\\
d_\ell\!\left(\phi_\ell(\mathbf{x}),
\phi_\ell(\mathbf{e}_{\mathcal{D}})\right)
&\leq \epsilon_\ell,\quad \forall\ell\in\mathcal{L},
\label{eq:sufficiency}
\end{align}
where $\mathbf{p}_e=\operatorname{softmax}(f(\mathbf{e}_{\mathcal{D}}))$.

Among all such explanations, the ideal solution is
\begin{equation}
\mathbf{M}_{\mathcal{D}}^{*}
=
\arg\min_{\mathbf{M}_{\mathcal{D}}}
\|\mathbf{M}_{\mathcal{D}}\|_{0}
\quad
\mathrm{s.t.}\;\eqref{eq:sufficiency}.
\label{eq:inverse}
\end{equation}

Equation~\eqref{eq:inverse} defines a \emph{constrained inverse problem}: unlike unconstrained model inversion, Min-CAM searches for a solution supported by the specific observed input while preserving the behavior induced by that input. Since the $\ell_0$ problem is combinatorial, we optimize a differentiable relaxation.

\subsection{Shared Optimization}
\label{sec:shared}

For either domain, unconstrained logits $\mathbf{Z}$ are mapped to
$\mathbf{P}=\sigma(\mathbf{Z})$ and thresholded as
$\mathbf{B}=\mathbb{I}[\mathbf{P}\geq\tau]$.
We use the straight-through mask
\begin{equation}
\widetilde{\mathbf{M}}
=
\mathbf{P}
+
\operatorname{sg}(\mathbf{B}-\mathbf{P}),
\label{eq:ste}
\end{equation}
so that the forward pass is binary while gradients follow $\mathbf{P}$.

For any explanation $\mathbf{e}$, classifier behavior is preserved using three complementary terms. Activation matching is
\begin{equation}
\mathcal{L}_{\mathrm{act}}
=
\sum_{\ell\in\mathcal{L}}
\alpha_\ell
\frac{
\|\phi_\ell(\mathbf{x})-\phi_\ell(\mathbf{e})\|_2^2
}{
|\phi_\ell(\mathbf{x})|
}.
\label{eq:act}
\end{equation}
The original decision and predictive distribution are preserved by
\begin{equation}
\mathcal{L}_{\mathrm{CE}}
=
-\log p_{f(\mathbf{e})}(y),
\qquad
\mathcal{L}_{\mathrm{KL}}
=
D_{\mathrm{KL}}
(\mathbf{p}_x\|\mathbf{p}_e).
\label{eq:output_losses}
\end{equation}
We combine them as
\begin{equation}
\mathcal{L}_{\mathrm{fid}}
=
\lambda_{\mathrm{act}}\mathcal{L}_{\mathrm{act}}
+
\lambda_{\mathrm{CE}}\mathcal{L}_{\mathrm{CE}}
+
\lambda_{\mathrm{KL}}\mathcal{L}_{\mathrm{KL}}.
\label{eq:fid}
\end{equation}

\subsection{Spatial Min-CAM}
\label{sec:spatial}

Spatial Min-CAM directly identifies image locations sufficient for the classifier. We optimize
$\mathbf{Z}_p\in\mathbb{R}^{1\times H\times W}$ using the shared relaxation in Eq.~\eqref{eq:ste}. The explanation is
\begin{equation}
\mathbf{e}_{p}
=
\widetilde{\mathbf{M}}_{p}\odot\mathbf{x},
\label{eq:spatial}
\end{equation}
where the mask is shared across RGB channels.

\subsubsection{Spatial Compactness Losses}

We use an \emph{area loss}
\begin{equation}
\mathcal{L}^{p}_{\mathrm{area}}
=
\frac{1}{HW}\|\mathbf{P}_{p}\|_{1},
\end{equation}
and a \emph{binarization loss}
\begin{equation}
\mathcal{L}^{p}_{\mathrm{bin}}
=
\frac{1}{HW}
\sum_{i,j}
P_{p}^{(i,j)}(1-P_{p}^{(i,j)}).
\end{equation}
Spatial coherence is encouraged with the total-variation loss
\begin{equation}
\mathcal{L}^{p}_{\mathrm{TV}}
=
\frac{\|\nabla_h\mathbf{P}_{p}\|_1}{(H-1)W}
+
\frac{\|\nabla_v\mathbf{P}_{p}\|_1}{H(W-1)}.
\label{eq:spatial_tv}
\end{equation}

\subsubsection{Spatial Robustness}

To prevent dependence on a fixed masking baseline, discarded pixels are replaced by
$\boldsymbol{\eta}_{p}\sim\mathcal{Q}_{p}$:
\begin{equation}
\widehat{\mathbf{e}}_{p}
=
\widetilde{\mathbf{M}}_{p}\odot\mathbf{x}
+
(1-\widetilde{\mathbf{M}}_{p})\odot\boldsymbol{\eta}_{p}.
\end{equation}
We require this perturbed explanation to retain the original class through
$\mathcal{L}^{p}_{\mathrm{rob}}
=-\log p_{f(\widehat{\mathbf{e}}_{p})}(y)$.

The complete spatial objective is
\begin{align}
\mathcal{L}_{p}
={}&
\mathcal{L}_{\mathrm{fid}}(\mathbf{x},\mathbf{e}_{p})
+\lambda^{p}_{a}\mathcal{L}^{p}_{\mathrm{area}}
+\lambda^{p}_{b}\mathcal{L}^{p}_{\mathrm{bin}}
\nonumber\\
&+
\lambda^{p}_{t}\mathcal{L}^{p}_{\mathrm{TV}}
+\lambda_{\mathrm{rob}}\mathcal{L}^{p}_{\mathrm{rob}} .
\label{eq:spatial_total}
\end{align}

\subsection{Spectral Min-CAM}
\label{sec:spectral}

Spectral Min-CAM searches for sufficient evidence directly in the Fourier representation. For a real-valued image,
\begin{equation}
\mathbf{X}
=
\operatorname{rFFT}_{2}(\mathbf{x})
\in
\mathbb{C}^{3\times H\times(W/2+1)}.
\end{equation}
We optimize
$\mathbf{Z}_{s}\in\mathbb{R}^{1\times H\times(W/2+1)}$
using the same binary relaxation. The spectral explanation is
\begin{equation}
\mathbf{e}_{s}
=
\operatorname{irFFT}_{2}
\left(
\widetilde{\mathbf{M}}_{s}\odot\mathbf{X}
\right).
\label{eq:spectral}
\end{equation}
The real scalar mask gates each complete complex coefficient, preserving its original magnitude and phase when selected.

\subsubsection{Spectral Compactness Losses}

Let $N_s=H(W/2+1)$. We minimize the spectral \emph{area loss}
\begin{equation}
\mathcal{L}^{s}_{\mathrm{area}}
=
\frac{1}{N_s}\|\mathbf{P}_{s}\|_{1},
\end{equation}
and \emph{binarization loss}
\begin{equation}
\mathcal{L}^{s}_{\mathrm{bin}}
=
\frac{1}{N_s}
\sum_{u,v}
P_s^{(u,v)}(1-P_s^{(u,v)}).
\end{equation}
We do not impose total variation in the spectral domain, since adjacency between Fourier coefficients does not carry the same geometric meaning as adjacency between image pixels.

\subsubsection{Spectral Robustness}

Discarded spectral coefficients are also perturbed. For
$\boldsymbol{\eta}_{s}\sim\mathcal{Q}_{s}$, let
$\mathbf{R}=\operatorname{rFFT}_{2}(\boldsymbol{\eta}_{s})$ and
\begin{equation}
\widehat{\mathbf{e}}_{s}
=
\operatorname{irFFT}_{2}
\left[
\widetilde{\mathbf{M}}_{s}\odot\mathbf{X}
+
(1-\widetilde{\mathbf{M}}_{s})\odot\mathbf{R}
\right].
\end{equation}
The robustness term is
$\mathcal{L}^{s}_{\mathrm{rob}}
=-\log p_{f(\widehat{\mathbf{e}}_{s})}(y)$.

The complete spectral objective is
\begin{align}
\mathcal{L}_{s}
={}&
\mathcal{L}_{\mathrm{fid}}(\mathbf{x},\mathbf{e}_{s})
+\lambda^{s}_{a}\mathcal{L}^{s}_{\mathrm{area}}
\nonumber\\
&+
\lambda^{s}_{b}\mathcal{L}^{s}_{\mathrm{bin}}
+\lambda_{\mathrm{rob}}\mathcal{L}^{s}_{\mathrm{rob}} .
\label{eq:spectral_total}
\end{align}

\subsection{Joint Spectral--Spatial Min-CAM}
\label{sec:joint}

Spatial and spectral Min-CAM independently minimize evidence in their respective representations. To allow the two representations to adapt to each other, we jointly optimize both masks using a spectral-to-spatial composition:
\begin{equation}
\mathbf{e}^{J}_{sp}
=
\widetilde{\mathbf{M}}_{p}
\odot
\operatorname{irFFT}_{2}
\left(
\widetilde{\mathbf{M}}_{s}
\odot
\operatorname{rFFT}_{2}(\mathbf{x})
\right).
\label{eq:joint}
\end{equation}

Both $\mathbf{Z}_{s}$ and $\mathbf{Z}_{p}$ are updated simultaneously, and all fidelity terms are computed between the final joint explanation $\mathbf{e}^{J}_{sp}$ and the original image. Thus,
\begin{equation}
(\mathbf{M}_{s}^{*},\mathbf{M}_{p}^{*})
=
\arg\min_{\mathbf{M}_{s},\mathbf{M}_{p}}
\mathcal{L}_{J}.
\end{equation}

The joint objective combines the shared behavioral constraint with compactness in both domains:
\begin{align}
\mathcal{L}_{J}
={}&
\mathcal{L}_{\mathrm{fid}}(\mathbf{x},\mathbf{e}^{J}_{sp})
+\lambda^{s}_{a}\mathcal{L}^{s}_{\mathrm{area}}
+\lambda^{s}_{b}\mathcal{L}^{s}_{\mathrm{bin}}
\nonumber\\
&+
\lambda^{p}_{a}\mathcal{L}^{p}_{\mathrm{area}}
+\lambda^{p}_{b}\mathcal{L}^{p}_{\mathrm{bin}}
+\lambda^{p}_{t}\mathcal{L}^{p}_{\mathrm{TV}}
\nonumber\\
&+
\lambda_{\mathrm{rob}}\mathcal{L}^{J}_{\mathrm{rob}} .
\label{eq:joint_total}
\end{align}

Here $\mathcal{L}^{J}_{\mathrm{rob}}$ applies the same complement-perturbation principle to the discarded spectral and spatial supports. Joint Min-CAM therefore seeks the smallest mutually adapted spectral--spatial evidence that preserves the classifier's decision and internal computation.

\section{Experimental Setup}
\label{sec:experiments}

We evaluate Min-CAM on ImageNet for spatial and spectral sufficient evidence, and on shape--texture cue-conflict images for joint spectral--spatial analysis. We follow the DD-CAM evaluation protocol and additionally report our domain-specific compactness--confidence measures.

\subsection{Datasets}

Our primary evaluation uses a balanced \textbf{2,000-image subset of the ILSVRC2012 validation set}, with two images per class. For the joint spectral--spatial analysis, we use the \textbf{1,280-image shape--texture cue-conflict benchmark} spanning 16 classes. The latter is used as a diagnostic setting to compare architecture-dependent sufficient evidence rather than as a new shape-bias benchmark.

\subsection{Models}

We evaluate \textbf{ResNet-18}, \textbf{VGG-16}, and \textbf{ViT-B/16}, representing CNNs with linear heads, CNNs with nonlinear heads, and Vision Transformers, respectively. Activation matching uses five representative depths with weights $(1,2,2,4,8)$: the initial ReLU and \texttt{layer1--layer4} for ResNet-18, \texttt{features[3,8,15,22,29]} for VGG-16, and encoder \texttt{layers \{1,3,6,9,11\}} for ViT-B/16. All inputs are resized to $224\times224$, and binary masks use a threshold of $\tau=0.5$.

\subsection{Evaluation Metrics}

We use the DD-CAM metrics for direct comparison. \textbf{Average Drop (AD)} measures the confidence decrease between the original image and its explanation, with lower values indicating stronger sufficiency. \textbf{Increase in Confidence (Inc)} reports the fraction of explanations whose target-class confidence exceeds that of the original image. \textbf{Average Drop in Deletion (ADD)} measures the confidence loss after removing the selected evidence and is interpreted as a necessity-oriented deletion metric. \textbf{Complexity (Com)} is the retained evidence fraction, while \textbf{Coherency (Coh)} measures the consistency between an explanation mask and the mask obtained when the explanation itself is re-explained. \textbf{ADCC} combines AD, Com, and Coh into a single summary score. For Spectral Min-CAM, the same metrics are computed on images reconstructed from retained and complementary Fourier coefficients.

We additionally report \textbf{Pixel Evidence F1 (PEF1)} and \textbf{Spectral Evidence F1 (SEF1)}, defined as the harmonic mean of \textbf{evidence compactness} $(1-r)$ and the \textbf{target-class confidence} preserved by the explanation, where $r$ is the retained evidence fraction. PEF1 uses the retained pixel fraction, while SEF1 uses the retained Fourier-coefficient fraction. Higher PEF1/SEF1 therefore indicates that high prediction confidence is preserved using less evidence. Complete metric definitions are provided in Appendix.
\begin{figure*}[t]
    \centering
    \begin{minipage}[t]{0.49\textwidth}
        \centering
        \includegraphics[width=\textwidth]{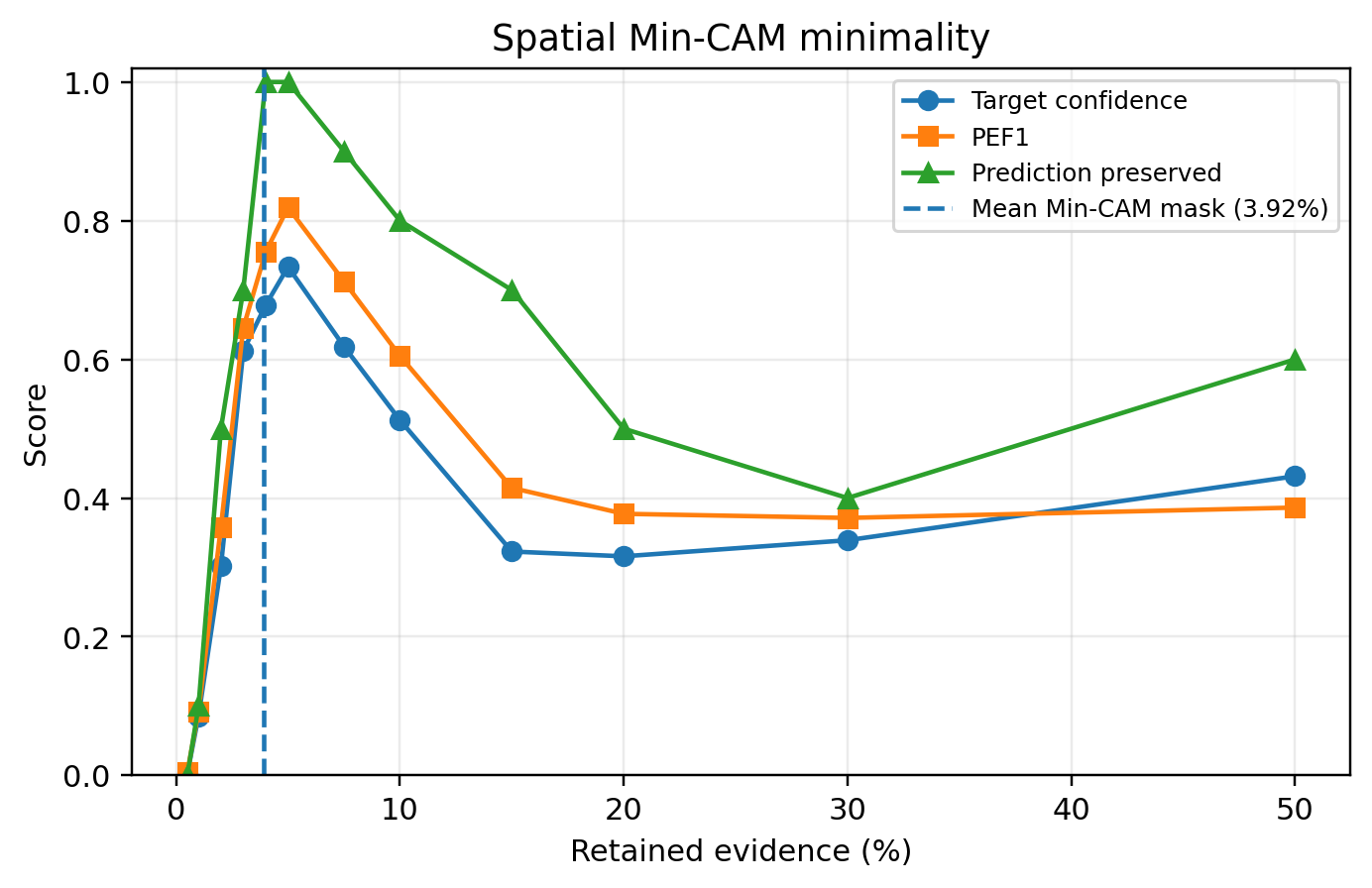}
    \end{minipage}
    \hfill
    \begin{minipage}[t]{0.49\textwidth}
        \centering
        \includegraphics[width=\textwidth]{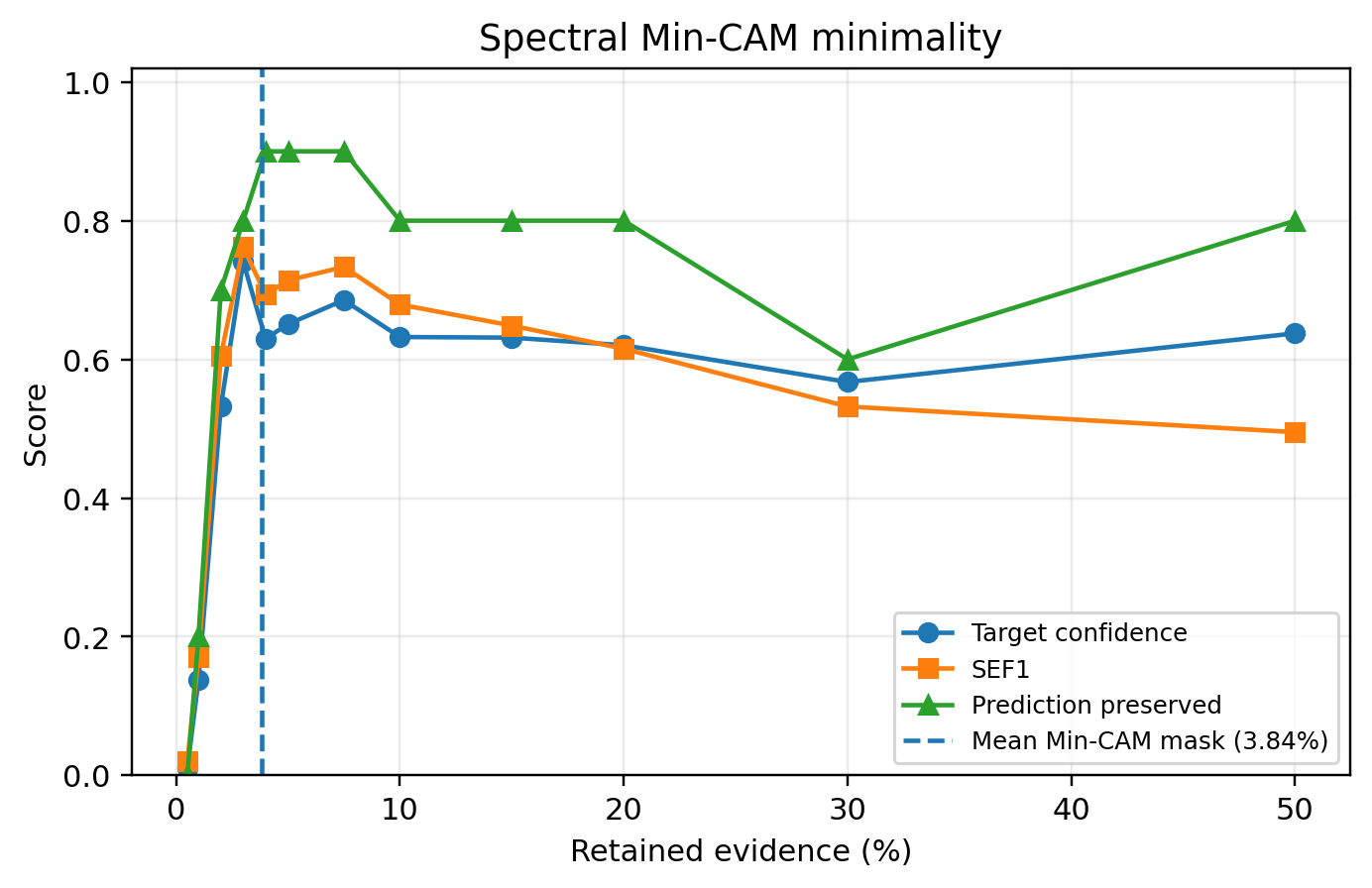}
    \end{minipage}
    \caption{
    \textbf{Empirical minimality of Spatial and Spectral Min-CAM on 100 ILSVRC2012 validation images.}
    The dashed vertical lines mark the mean evidence retained by the optimized Min-CAM masks: \textbf{3.92\%} in the spatial domain and \textbf{3.84\%} in the spectral domain.
    }
    \label{fig:minimality}
\end{figure*}

\begin{table}[t]
\centering
\caption{
Minimal sufficient evidence identified by Spatial and Spectral Min-CAM.
Lower retained percentage indicates greater compactness, while higher
PEF1/SEF1 indicates a better compactness--confidence trade-off.
}
\label{tab:mincam_retained_ef1}
\resizebox{0.66\columnwidth}{!}{
\begin{tabular}{lccc}
\toprule
\textbf{Model} &
\textbf{Domain} &
\textbf{Retained (\%)}$\downarrow$ &
\textbf{PEF1/SEF1}$\uparrow$ \\
\midrule

\multirow{2}{*}{ResNet-18}
& Spatial  & 4.6689 & 0.9238 \\
& Spectral & \textbf{3.3496} & \textbf{0.9471} \\
\midrule

\multirow{2}{*}{VGG-16}
& Spatial  & \textbf{4.6247} & 0.9179 \\
& Spectral & 6.7275 & \textbf{0.9255} \\
\midrule

\multirow{2}{*}{ViT-B/16}
& Spatial  & 2.3971 & \textbf{0.9391} \\
& Spectral & \textbf{1.7642} & 0.9370 \\
\bottomrule
\end{tabular}
}
\end{table}

\section{Results}
\label{sec:results}

We first quantify the evidence retained by Spatial and Spectral Min-CAM and then compare their faithfulness with existing explanation methods.

\subsection{Minimal Spatial and Spectral Evidence}
Table~\ref{tab:mincam_retained_ef1} reports retained evidence together with PEF1/SEF1. Spatial Min-CAM retains only \textbf{3.90\%} of the image evidence on average with PEF1 \textbf{0.9269}, while Spectral Min-CAM retains \textbf{3.95\%} of the Fourier coefficients with SEF1 \textbf{0.9365}. ViT-B/16 yields the most compact explanations in both domains, retaining only \textbf{2.40\%} spatial and \textbf{1.76\%} spectral evidence. VGG-16, in contrast, requires more spectral than spatial evidence, showing that minimal sufficient evidence depends on the representation domain. Representative spatial and spectral explanations across the three architectures are shown in Fig.~\ref{fig:mincam_examples}.

\subsection{Implementation Details}

We use a single hyperparameter setting for each Min-CAM formulation across all three architectures, without model-specific tuning. Masks are optimized for \textbf{1000 steps} using Adam with learning rate $5\times10^{-3}$ and threshold $\tau=0.5$. We use $\lambda_{\mathrm{act}}=10$, $\lambda_{\mathrm{CE}}=20$, $\lambda_{\mathrm{KL}}=30$, $\lambda_{\mathrm{bin}}=40$, and $\lambda_{\mathrm{rob}}=50$ for both domains. Spatial Min-CAM uses $\lambda_{\mathrm{area}}=2000$ and $\lambda_{\mathrm{TV}}=3000$, while Spectral Min-CAM uses $\lambda_{\mathrm{area}}=3000$. The same settings transfer across ResNet-18, VGG-16, and ViT-B/16, indicating strong cross-architecture transferability. Dataset-scale evaluation uses batches of \textbf{32} on a \textbf{6\,GB GPU}.

\subsection{Comparison with Prior Explanation Methods}

We compare Min-CAM with DD-CAM and representative CAM-based methods using the DD-CAM evaluation protocol. Spatial Min-CAM is directly comparable with conventional spatial explanations, while Spectral Min-CAM applies the same metrics to images reconstructed from retained or complementary Fourier coefficients.

Relative to DD-CAM, Spatial Min-CAM reduces average retained evidence from \textbf{21.06\% to 3.90\%}, an \textbf{81.5\% reduction}, and lowers AD from \textbf{0.1278 to 0.0050}, a \textbf{96.1\% reduction}. Inc simultaneously increases from \textbf{0.4598 to 0.7868}, corresponding to a \textbf{71.1\% increase}.

Spectral Min-CAM further reduces average AD to \textbf{0.0011}, a \textbf{99.1\% reduction} relative to DD-CAM, while Inc reaches \textbf{0.8728}, an \textbf{89.8\% increase}. Its ADD also rises from \textbf{0.4424 to 0.7779}, a \textbf{75.8\% increase}, showing complementary sufficiency and deletion behavior: the selected spectral evidence preserves the prediction when retained but causes substantially greater degradation when removed.

Runtime should be interpreted in the context of hardware and implementation. Min-CAM optimizes independent masks for individual inputs, making explanation generation highly parallelizable across both images and devices. The reported times therefore depend strongly on GPU capacity and batch size and can be reduced through larger batches, multiple GPUs, or parallel execution.

\begin{table*}[t]
\centering
\caption{
Comparison on ImageNet.
Spatial Min-CAM results are directly comparable with conventional
spatial explanation methods. Spectral Min-CAM applies the same
faithfulness criteria in the Fourier domain, where explanation and
deletion images are reconstructed from the retained and complementary
frequency coefficients, respectively.
Higher is better for ADCC, Coh, Inc, and ADD; lower is better for
AD, Com, and Time.
}
\label{tab:spatial_spectral_mincam}

\resizebox{\textwidth}{!}{
\begin{tabular}{llccccccc}
\toprule
\textbf{Group} &
\textbf{Approach} &
\textbf{ADCC}$\uparrow$ &
\textbf{AD}$\downarrow$ &
\textbf{Coh}$\uparrow$ &
\textbf{Com}$\downarrow$ &
\textbf{Inc}$\uparrow$ &
\textbf{ADD}$\uparrow$ &
\textbf{Time}$\downarrow$ \\
\midrule

\multirow{10}{*}{CNN Linear Heads}
& DD-CAM       & 0.8087 & 0.1393 & \textbf{0.9877} & 0.2137 & 0.4673 & 0.3873 & 1.5443 \\
& Grad-CAM     & 0.8010 & 0.1530 & 0.9790 & 0.2517 & 0.4200 & 0.3823 & 0.0240 \\
& Grad-CAM++   & 0.7727 & 0.1973 & 0.9857 & 0.2517 & 0.3590 & 0.3747 & 0.0290 \\
& XGrad-CAM    & 0.8010 & 0.1537 & 0.9790 & 0.2517 & 0.3740 & 0.3823 & \textbf{0.0140} \\
& Layer-CAM    & 0.7653 & 0.1980 & 0.9807 & 0.2450 & 0.3463 & 0.3500 & 0.0540 \\
& Score-CAM    & 0.7937 & 0.1653 & 0.9450 & 0.2300 & 0.4370 & 0.3560 & 1.6460 \\
& Ablation-CAM & 0.7803 & 0.1920 & 0.9580 & 0.2197 & 0.4023 & 0.3627 & 1.5463 \\
& Recipro-CAM  & 0.7649 & 0.1510 & 0.9680 & 0.2246 & 0.4254 & 0.3715 & 0.0145 \\
\cmidrule(lr){2-9}
& \textbf{Spatial Min-CAM}
    & 0.9093 & 0.0032 & 0.8034 & 0.0467 & 0.7470 & 0.3798 & 2.5510 \\
& \textbf{Spectral Min-CAM}
    & \textbf{0.9486} & \textbf{0.0010} & 0.8886 &
      \textbf{0.0335} & \textbf{0.8830} & \textbf{0.8131} & 2.5306 \\
\midrule

\multirow{10}{*}{CNN Non-Linear Heads}
& DD-CAM       & 0.7873 & 0.1610 & \textbf{0.9827} & 0.2170 & 0.3120 & 0.5423 & 1.8267 \\
& Grad-CAM     & 0.7437 & 0.1913 & 0.9437 & 0.2567 & 0.2790 & 0.5120 & 0.0110 \\
& Grad-CAM++   & 0.7303 & 0.2077 & 0.9737 & 0.2373 & 0.2727 & 0.5217 & 0.0210 \\
& XGrad-CAM    & 0.7500 & 0.1927 & 0.9500 & 0.2547 & 0.3113 & 0.5110 & \textbf{0.0107} \\
& Layer-CAM    & 0.7033 & 0.2993 & 0.9643 & 0.1880 & 0.2843 & 0.5070 & 0.1347 \\
& Score-CAM    & 0.7740 & 0.1677 & 0.9450 & 0.2383 & 0.2560 & 0.5223 & 1.2117 \\
& Ablation-CAM & 0.7507 & 0.2413 & 0.9707 & 0.2253 & 0.2820 & 0.5397 & 1.1983 \\
& Recipro-CAM  & 0.7754 & 0.1735 & 0.9755 & 0.2815 & 0.2929 & 0.4813 & 0.0184 \\
\cmidrule(lr){2-9}
& \textbf{Spatial Min-CAM}
    & 0.9034 & 0.0112 & 0.7955 & \textbf{0.0462} & 0.6480 & 0.3268 & 2.5871 \\
& \textbf{Spectral Min-CAM}
    & \textbf{0.9425} & \textbf{0.0016} & 0.9029 &
      0.0673 & \textbf{0.7955} & \textbf{0.8672} & 2.6057 \\
\midrule

\multirow{10}{*}{Vision Transformers}
& DD-CAM       & 0.7985 & 0.0832 & \textbf{0.9950} & 0.2010 & 0.6000 & 0.3975 & 1.9301 \\
& Grad-CAM     & 0.1721 & 0.7851 & 0.7244 & 0.2303 & 0.0929 & 0.1147 & 0.0415 \\
& Grad-CAM++   & 0.1345 & 0.8563 & 0.7479 & 0.1498 & 0.1000 & 0.0793 & 0.0260 \\
& XGrad-CAM    & 0.2190 & 0.8611 & 0.7331 & 0.1182 & 0.0200 & 0.0549 & \textbf{0.0238} \\
& Layer-CAM    & 0.1831 & 0.9468 & 0.7704 & 0.1930 & 0.0150 & 0.1491 & 0.0273 \\
& Score-CAM    & 0.8103 & 0.1529 & 0.8641 & 0.2883 & 0.2250 & 0.2028 & 4.0864 \\
& Ablation-CAM & 0.4389 & 0.5615 & 0.8280 & 0.1618 & 0.3000 & 0.1062 & 6.9294 \\
& Recipro-CAM  & 0.6889 & 0.1381 & 0.9850 & 0.5351 & 0.4250 & 0.3954 & 0.0704 \\
\cmidrule(lr){2-9}
& \textbf{Spatial Min-CAM}
    & 0.9144 & \textbf{0.0004} & 0.7980 & 0.0240 &
      \textbf{0.9655} & 0.1444 & 5.5525 \\
& \textbf{Spectral Min-CAM}
    & \textbf{0.9744} & 0.0006 & 0.9436 &
      \textbf{0.0176} & 0.9399 & \textbf{0.6532} & 4.4773 \\
\bottomrule
\end{tabular}
}
\end{table*}

\section{Empirical Minimality}

We further evaluate whether the evidence selected by Min-CAM lies near a minimal sufficient operating point by generating Spatial and Spectral Min-CAM explanations for \textbf{100 images} from the same ILSVRC2012 validation subset used in the main evaluation. Starting from the learned soft mask for each explanation, we rank pixels or Fourier coefficients by their learned importance and progressively retain larger top-$k$ evidence budgets. The classifier is then reevaluated at each budget without re-optimizing the mask. Figure~\ref{fig:minimality} shows the average target-class confidence, PEF1/SEF1, and prediction-preservation rate as the retained budget is varied. 

In Spatial Min-CAM, the masks retain \textbf{3.92\%} evidence on average. Both target confidence, prediction preservation rate and PEF1 increase rapidly as the budget approaches this region. Increasing the retained evidence further does not improve the compactness--confidence trade-off; instead, PEF1 decreases as progressively more pixels are included. Similarly, Spectral Min-CAM also selects an average of only \textbf{3.84\%} of the Fourier coefficients. SEF1 and target confidence rise sharply at small budgets and enter a high-performing regime close to the Min-CAM-selected mask size. Beyond this region, retaining additional coefficients provides limited confidence benefit while SEF1 gradually decreases.

These budget sweeps provide empirical evidence that the masks produced by Min-CAM are located close to a compact sufficient regime in both representation domains. In particular, substantially smaller masks fail to preserve the prediction reliably, whereas substantially larger masks add evidence without producing a corresponding improvement in explanation quality. The result therefore supports that Min-CAM is identifying compact sufficient evidence rather than achieving high fidelity simply by retaining an unnecessarily large portion of the input.

\begin{table}[h]
\centering
\caption{
Leave-one-loss-out ablation on 100 ImageNet images. Different loss terms favor different explanation properties. The area term primarily controls compactness, while activation matching and robustness improve deletion-based faithfulness.
}
\label{tab:loss_ablation}
\resizebox{0.75\columnwidth}{!}{
\begin{tabular}{llcccc}
\toprule
\textbf{Domain} &
\textbf{Variant} &
\textbf{Retained (\%)}$\downarrow$ &
\textbf{PEF1/SEF1}$\uparrow$ &
\textbf{AD}$\downarrow$ &
\textbf{ADD}$\uparrow$ \\
\midrule

\multirow{4}{*}{Spatial}
& Full
& 3.783
& 0.9316
& 0.0011
& 0.5487 \\

& w/o Act
& 2.944
& \textbf{0.9404}
& \textbf{0.0000}
& 0.2735 \\

& w/o Area
& 50.155
& 0.6442
& 0.0013
& \textbf{0.9996} \\

& w/o Robust
& \textbf{1.584}
& 0.9343
& 0.0027
& 0.2978 \\

\midrule

\multirow{4}{*}{Spectral}
& Full
& 3.984
& 0.9523
& \textbf{0.0000}
& 0.9437 \\

& w/o Act
& 2.645
& 0.9546
& 0.0008
& 0.8891 \\

& w/o Area
& 51.847
& 0.6329
& \textbf{0.0000}
& \textbf{0.9963} \\

& w/o Robust
& \textbf{1.843}
& \textbf{0.9594}
& \textbf{0.0000}
& 0.8461 \\

\bottomrule
\end{tabular}
}
\end{table}

\section{Loss Ablation}

Table~\ref{tab:loss_ablation} shows that the individual loss terms favor different aspects of explanation quality. The \textbf{area loss} is the dominant compactness constraint: removing it increases retained evidence from \textbf{3.78\% to 50.16\%} spatially and from \textbf{3.98\% to 51.85\%} spectrally, with a corresponding large decrease in PEF1/SEF1.

Activation matching and robustness exhibit a different trade-off. Removing either term can produce smaller masks and comparable or slightly higher PEF1/SEF1, but deletion faithfulness deteriorates. In the spatial domain, removing activation matching reduces ADD from \textbf{0.5487 to 0.2735}, while removing robustness reduces it to \textbf{0.2978}. The same trend is observed spectrally, where ADD decreases from \textbf{0.9437} for the full objective to \textbf{0.8891} without activation matching and \textbf{0.8461} without robustness.

These results indicate that the loss terms optimize complementary properties rather than a single common metric. Compactness-oriented terms reduce the amount of retained evidence, whereas activation and robustness constraints favor evidence that is more strongly tied to the classifier's decision under deletion. The full Min-CAM objective therefore balances compactness, prediction preservation, and deletion-based faithfulness rather than maximizing any individual metric in isolation.

\begin{table}[t]
\centering
\caption{
Joint spectral--spatial Min-CAM on shape--texture cue-conflict images.
}
\label{tab:joint_cue_conflict}
\resizebox{0.75\columnwidth}{!}{
\begin{tabular}{lcccc}
\toprule
\textbf{Model} &
\textbf{Spatial (\%)}$\downarrow$ &
\textbf{Spectral (\%)}$\downarrow$ &
\textbf{PEF1}$\uparrow$ &
\textbf{SEF1}$\uparrow$ \\
\midrule
ResNet-18 & 6.49 & 1.84 & 0.854 & 0.873 \\
ViT-B/16  & \textbf{3.97} & \textbf{1.60} & \textbf{0.895} & \textbf{0.905} \\
\bottomrule
\end{tabular}
}
\end{table}

\section{Joint Spectral--Spatial Analysis}
\label{sec:cue_conflict}

We use the joint spectral--spatial formulation on the 1,280-image, 16-class shape--texture cue-conflict benchmark to examine architecture-dependent sufficient evidence. Each image combines the shape of one class with the texture of another. Table~\ref{tab:joint_cue_conflict} summarizes the resulting compactness and fidelity for ResNet-18 and ViT-B/16.

ResNet-18 retains \textbf{6.49\%} spatial and \textbf{1.84\%} spectral evidence, whereas ViT-B/16 requires only \textbf{3.97\%} and \textbf{1.60\%}, respectively. ViT-B/16 also achieves higher PEF1/SEF1 (\textbf{0.895/0.905}) than ResNet-18 (\textbf{0.854/0.873}). Thus, under the same objective and cue-conflict setting, the sufficient representations recovered for ViT-B/16 are more compact while maintaining stronger fidelity.

Both architectures predominantly retain low-frequency coefficients, although their spectral allocation varies across prediction types. Overall, these results further support that minimal sufficient evidence is architecture- and representation-dependent.

\section{Conclusion}

We introduced \textbf{Min-CAM}, a post-hoc framework that formulates explanation generation as a constrained inverse problem and directly searches for compact sufficient evidence in the input. Its spatial and spectral variants identify decision-preserving pixels and Fourier coefficients, while the joint formulation enables analysis across both representation domains. On ImageNet, Min-CAM achieves state-of-the-art performance among the compared sufficient-explanation methods, preserving classifier behavior with substantially less evidence and markedly improving fidelity and deletion-based faithfulness over DD-CAM. The results also show that compact sufficient evidence is not a fixed property of the input alone. It varies with both the representation domain and the underlying architecture. The joint cue-conflict analysis further demonstrates that ViT-B/16 can preserve its decisions using a more compact spectral--spatial representation than ResNet-18 under the same optimization objective. Beyond improved explanation metrics, Min-CAM provides a common framework for studying how different models compress decision-relevant evidence across pixels and frequencies. Overall, our findings suggest that model decisions can often be characterized by highly compressed, faithful, and representation-dependent evidence.

\bibliography{iclr2027_conference}
\bibliographystyle{iclr2027_conference}

\appendix
\newpage
\section{Evaluation Metrics}
\label{app:metrics}

This appendix provides the complete definitions of the evaluation metrics used in the main paper. For an input image $\mathbf{x}$, let $y$ denote the original predicted class and define
\begin{equation}
Y=p_y(\mathbf{x}),\qquad
O=p_y(\mathbf{e}),\qquad
D=p_y(\mathbf{e}^{\mathrm{del}}),
\end{equation}
where $\mathbf{e}$ is the generated explanation and $\mathbf{e}^{\mathrm{del}}$ is the corresponding deletion image obtained by removing the selected evidence.

\paragraph{Average Drop (AD).}
Average Drop measures the relative reduction in target-class confidence when the classifier is evaluated using the explanation:
\begin{equation}
\mathrm{AD}
=
\frac{\max(Y-O,0)}{Y}.
\end{equation}
Lower AD indicates stronger preservation of the original prediction and therefore greater sufficiency of the retained evidence.

\paragraph{Increase in Confidence (Inc).}
Increase in Confidence indicates whether the explanation produces a higher target-class confidence than the original image:
\begin{equation}
\mathrm{Inc}
=
\mathbb{I}[O>Y].
\end{equation}
The reported dataset-level value is the average of this indicator across all evaluated images. Higher Inc indicates that the retained evidence frequently isolates information that is more predictive of the target class than the complete input.

\paragraph{Average Drop in Deletion (ADD).}
Average Drop in Deletion measures the relative decrease in target-class confidence after removing the selected evidence:
\begin{equation}
\mathrm{ADD}
=
\frac{\max(Y-D,0)}{Y}.
\end{equation}
Higher ADD indicates that deleting the selected evidence causes a larger degradation in the original prediction. We therefore interpret ADD as a necessity-oriented deletion measure complementary to the sufficiency-oriented AD metric.

\paragraph{Complexity (Com).}
Complexity measures the fraction of available evidence retained by the explanation. For a binary mask $\mathbf{B}$ containing $N$ candidate elements,
\begin{equation}
\mathrm{Com}
=
\frac{\|\mathbf{B}\|_0}{N}.
\end{equation}
For Spatial Min-CAM, $N=HW$, whereas for Spectral Min-CAM,
\begin{equation}
N=H\left(\frac{W}{2}+1\right).
\end{equation}
Lower complexity indicates a more compact explanation.

\paragraph{Coherency (Coh).}
Coherency measures the stability of the explanation under re-explanation. Min-CAM is applied again to the generated explanation, and the resulting mask is compared with the original explanation mask. Let $\rho$ denote their Pearson correlation. We define
\begin{equation}
\mathrm{Coh}
=
\frac{\rho+1}{2}.
\end{equation}
The transformation maps Pearson correlation from $[-1,1]$ to $[0,1]$, with higher Coh indicating stronger consistency.

\paragraph{ADCC.}
Following DD-CAM, ADCC combines confidence preservation, compactness, and coherency using the harmonic mean
\begin{equation}
\mathrm{ADCC}
=
3
\left(
\frac{1}{\mathrm{Coh}}
+
\frac{1}{1-\mathrm{Com}}
+
\frac{1}{1-\mathrm{AD}}
\right)^{-1}.
\end{equation}
Higher ADCC therefore indicates a better joint trade-off between explanation consistency, evidence compactness, and preservation of the original target confidence.

\paragraph{Pixel and Spectral Evidence F1.}
We additionally introduce PEF1 and SEF1 to directly summarize the trade-off between explanation compactness and target-class confidence. Let $r$ denote the fraction of evidence retained by an explanation and define its compactness as
\begin{equation}
c=1-r.
\end{equation}
Let
\begin{equation}
p=O
\end{equation}
denote the target-class confidence obtained from the explanation. We define Evidence F1 as the harmonic mean of \textbf{compactness} and \textbf{target-class confidence}:
\begin{equation}
\mathrm{EF1}
=
\frac{2cp}{c+p}.
\end{equation}

When $r$ is the retained pixel fraction, we refer to this metric as \textbf{Pixel Evidence F1 (PEF1)}:
\begin{equation}
\mathrm{PEF1}
=
\frac{
2(1-r_p)\,p
}{
(1-r_p)+p
}.
\end{equation}
When $r$ is the retained Fourier-coefficient fraction, we refer to it as \textbf{Spectral Evidence F1 (SEF1)}:
\begin{equation}
\mathrm{SEF1}
=
\frac{
2(1-r_s)\,p
}{
(1-r_s)+p
}.
\end{equation}
Thus, a high PEF1 or SEF1 requires the explanation to simultaneously retain little evidence and preserve high confidence in the original target class.

\paragraph{Spectral Evaluation.}
For Spectral Min-CAM, all confidence-based metrics are computed on images reconstructed from the selected Fourier coefficients. Given the binary spectral mask $\mathbf{B}_s$, the retained-frequency explanation is
\begin{equation}
\mathbf{e}_{s}
=
\operatorname{irFFT}_{2}
\left(
\mathbf{B}_{s}
\odot
\operatorname{rFFT}_{2}(\mathbf{x})
\right).
\end{equation}
The corresponding deletion image is reconstructed from the complementary frequencies:
\begin{equation}
\mathbf{e}^{\mathrm{del}}_{s}
=
\operatorname{irFFT}_{2}
\left(
(1-\mathbf{B}_{s})
\odot
\operatorname{rFFT}_{2}(\mathbf{x})
\right).
\end{equation}
AD, Inc, ADD, Coh, Com, and ADCC are then evaluated using these reconstructed images in exactly the same manner as for the spatial explanations.

\paragraph{Interpretation Across Domains.}
Spatial and spectral complexity quantify evidence in different representation spaces. Consequently, a retained pixel and a retained Fourier coefficient are not treated as equivalent physical units. PEF1 and SEF1 should therefore primarily be interpreted within their respective domains, while the common confidence-based metrics allow the behavioral fidelity of Spatial and Spectral Min-CAM to be assessed under the same evaluation protocol.

\newpage

\section{Loss Ablation}
\label{sec:ablation}

We study the contribution of the individual objective terms using two complementary ablations on \textbf{100 ILSVRC2012 validation images sampled from 100 distinct classes} with ResNet-18. The same fixed image subset is used in both experiments. First, we perform a \emph{leave-one-loss-out} analysis, starting from the complete Min-CAM objective and removing one term at a time. Second, we progressively construct the objective by adding losses in the order activation matching, cross-entropy, KL divergence, area, binarization, spatial total variation where applicable, and robustness. All active losses retain the weights used in the main experiments, without ablation-specific tuning. Together, these experiments reveal which terms are essential to compactness, prediction preservation, and deletion-based faithfulness.

\subsection{Leave-One-Loss-Out Ablation}
\label{sec:ablation_leave_one_out}

Table~\ref{tab:ablation_leave_one_out} reports the effect of removing individual terms from the complete objective. The clearest result in both domains concerns the \textbf{area loss}. Removing it increases the retained spatial evidence from \textbf{4.37\% to 50.92\%} and the spectral evidence from \textbf{4.08\% to 51.71\%}. This simultaneously reduces PEF1/SEF1 from $0.9257/0.9430$ to $0.6377/0.6294$. The area term is therefore the primary mechanism enforcing compactness.

The \textbf{cross-entropy loss} is important for prediction preservation. Spatially, removing it reduces target confidence from $0.9019$ to $0.8197$ and PEF1 from $0.9257$ to $0.8639$. Spectrally, the corresponding confidence decreases from $0.9317$ to $0.8507$, SEF1 falls from $0.9430$ to $0.8809$, and AD increases from $0.0005$ to $0.0149$. Thus, explicit target-class supervision is important even when activation matching and distribution matching are retained.

Activation matching exhibits a different role. Removing $L_{\mathrm{act}}$ produces more compact masks and slightly higher PEF1/SEF1, but substantially weakens deletion-based faithfulness. Spatial ADD decreases from $0.4258$ to $0.2880$, while spectral ADD decreases from $0.8512$ to $0.7845$. This suggests that matching internal representations discourages solutions that preserve output confidence using evidence that is less strongly tied to the classifier's original computation.

The \textbf{robustness term} has its strongest effect in the spectral domain. Removing it reduces retained evidence from $4.08\%$ to $2.16\%$ and slightly increases SEF1, but AD increases from $0.0005$ to $0.0097$ and ADD decreases from $0.8512$ to $0.7673$. The resulting masks are therefore smaller but less faithful under both retention and deletion. Spatially, the effect is mixed: removing robustness produces a considerably smaller mask while preserving similar PEF1, although confidence decreases and AD increases. Therefore robustness primarily as a constraint against fragile compact solutions rather than as a sparsity mechanism.

The remaining regularizers have comparatively smaller effects. Removing the binarization term changes retained evidence and PEF1/SEF1 only marginally in both domains, although spectral ADD decreases slightly. Spatial TV influences the support size, with its removal increasing retained evidence from $4.37\%$ to $6.07\%$, but its effects on fidelity metrics are mixed. Finally, removing KL divergence increases PEF1/SEF1 and target confidence, while producing modest degradation in AD or ADD. Hence, among the metrics considered here, KL provides weaker incremental benefit than CE, activation matching, area, or robustness.

\begin{table*}[t]
\centering
\caption{\textbf{Leave-one-loss-out ablation on 100 ImageNet images from distinct classes using ResNet-18.}
Lower retained evidence and AD are better; higher PEF1/SEF1, confidence, and ADD are better. Best values for each metric within each domain are shown in bold.}
\label{tab:ablation_leave_one_out}
\resizebox{\textwidth}{!}{
\begin{tabular}{llccccc}
\toprule
\textbf{Domain} & \textbf{Variant}
& \textbf{Retained (\%)}$\downarrow$
& \textbf{PEF1/SEF1}$\uparrow$
& \textbf{Conf.}$\uparrow$
& \textbf{AD}$\downarrow$
& \textbf{ADD}$\uparrow$ \\
\midrule
\multirow{8}{*}{Spatial}
& Full       & 4.371  & 0.9257 & 0.9019 & 0.0030 & 0.4258 \\
& w/o Act    & 3.560  & 0.9398 & 0.9197 & 0.0022 & 0.2880 \\
& w/o CE     & 5.558  & 0.8639 & 0.8197 & 0.0059 & 0.4592 \\
& w/o KL     & 4.208  & \textbf{0.9475} & \textbf{0.9385} & 0.0059 & 0.4157 \\
& w/o Area   & 50.918 & 0.6377 & 0.9150 & 0.0024 & \textbf{0.9706} \\
& w/o Bin    & 4.505  & 0.9237 & 0.8996 & 0.0030 & 0.4742 \\
& w/o TV     & 6.067  & 0.9206 & 0.9080 & \textbf{0.0003} & 0.4816 \\
& w/o Robust & \textbf{2.057} & 0.9255 & 0.8849 & 0.0051 & 0.4474 \\
\midrule
\multirow{7}{*}{Spectral}
& Full       & 4.077  & 0.9430 & 0.9317 & \textbf{0.0005} & 0.8512 \\
& w/o Act    & 2.807  & 0.9529 & 0.9374 & \textbf{0.0005} & 0.7845 \\
& w/o CE     & 3.958  & 0.8809 & 0.8507 & 0.0149 & 0.8409 \\
& w/o KL     & 3.788  & \textbf{0.9563} & \textbf{0.9557} & 0.0077 & 0.8421 \\
& w/o Area   & 51.705 & 0.6294 & 0.9090 & 0.0046 & \textbf{0.9913} \\
& w/o Bin    & 4.145  & 0.9423 & 0.9313 & \textbf{0.0005} & 0.8352 \\
& w/o Robust & \textbf{2.157} & 0.9493 & 0.9330 & 0.0097 & 0.7673 \\
\bottomrule
\end{tabular}
}
\end{table*}
\subsection{Progressive Construction of the Objective}
\label{sec:ablation_progressive}

We next examine how explanation behavior changes as the complete objective is constructed progressively. The results in Table~\ref{tab:ablation_progressive} complement the removal experiment and make the role of the compactness and fidelity terms particularly clear.

With \textbf{activation matching alone}, Min-CAM retains approximately half of the available evidence: $51.36\%$ spatially and $53.02\%$ spectrally. The resulting explanations already exhibit very high ADD, indicating that the retained evidence contains decision-critical information, but they are far from compact. Adding \textbf{cross-entropy} substantially improves target confidence, from $0.8008$ to $0.9638$ spatially and from $0.8342$ to $0.9585$ spectrally. PEF1/SEF1 consequently rises from $0.5911$ to $0.6561/0.6449$. This independently confirms the importance of CE observed in the leave-one-out experiment.

Adding \textbf{KL divergence} produces comparatively small changes. Spatial retained evidence remains essentially unchanged ($50.24\%\rightarrow50.26\%$), while PEF1 and target confidence decrease slightly. A similarly small change is observed spectrally. KL therefore acts as a secondary distribution-preservation constraint rather than a dominant determinant of explanation compactness or target-class fidelity.

The largest transition occurs when the \textbf{area loss} is introduced. Spatial retention collapses from $50.26\%$ to only $3.40\%$, while PEF1 increases from $0.6415$ to $0.9327$. Spectrally, retention falls from $51.54\%$ to $2.16\%$, while SEF1 increases from $0.6362$ to $0.9476$. This mirrors the leave-one-out results and provides strong evidence that the area term is indispensable for converting decision-preserving evidence into a compact explanation.

Adding the \textbf{binarization term} changes support size only slightly, but improves ADD from $0.4708$ to $0.4918$ spatially and from $0.7586$ to $0.7900$ spectrally. Its contribution is therefore modest but consistent with encouraging cleaner discrete evidence selection.

For Spatial Min-CAM, introducing \textbf{TV} further reduces retained evidence from $3.50\%$ to $2.57\%$, but also slightly reduces confidence and increases AD. Together with the leave-one-out experiment, this indicates that TV primarily alters the spatial organization and compactness of the selected support rather than uniformly improving prediction-level faithfulness.

\begin{table*}[t]
\centering
\caption{\textbf{Progressive construction of the Min-CAM objective on the same 100-image ResNet-18 subset.}
Each row adds one loss to the preceding configuration. Best values for each metric within each domain are shown in bold.}
\label{tab:ablation_progressive}
\resizebox{\textwidth}{!}{
\begin{tabular}{llccccc}
\toprule
\textbf{Domain} & \textbf{Active Objective}
& \textbf{Retained (\%)}$\downarrow$
& \textbf{PEF1/SEF1}$\uparrow$
& \textbf{Conf.}$\uparrow$
& \textbf{AD}$\downarrow$
& \textbf{ADD}$\uparrow$ \\
\midrule
\multirow{7}{*}{Spatial}
& Act       & 51.355 & 0.5911 & 0.8008 & 0.0016 & 0.9492 \\
& + CE      & 50.244 & 0.6561 & \textbf{0.9638} & \textbf{0.0004} & 0.9721 \\
& + KL      & 50.255 & 0.6415 & 0.9108 & 0.0005 & \textbf{0.9778} \\
& + Area    & 3.401  & 0.9327 & 0.9073 & \textbf{0.0004} & 0.4708 \\
& + Bin     & 3.500  & \textbf{0.9337} & 0.9095 & \textbf{0.0004} & 0.4918 \\
& + TV      & \textbf{2.566} & 0.9266 & 0.8893 & 0.0044 & 0.4288 \\
& + Robust  & 4.430  & 0.9277 & 0.9054 & 0.0033 & 0.4608 \\
\midrule
\multirow{6}{*}{Spectral}
& Act       & 53.020 & 0.5911 & 0.8342 & 0.0044 & 0.9851 \\
& + CE      & 51.380 & 0.6449 & \textbf{0.9585} & 0.0018 & \textbf{0.9971} \\
& + KL      & 51.536 & 0.6362 & 0.9289 & 0.0014 & 0.9953 \\
& + Area    & 2.159  & 0.9476 & 0.9307 & 0.0098 & 0.7586 \\
& + Bin     & \textbf{2.144} & \textbf{0.9480} & 0.9308 & 0.0098 & 0.7900 \\
& + Robust  & 4.066  & 0.9419 & 0.9294 & \textbf{0.0006} & 0.8628 \\
\bottomrule
\end{tabular}
}
\end{table*}

Finally, adding \textbf{robustness} restores a stronger balance between compactness and fidelity. Spatially, confidence increases from $0.8893$ to $0.9054$ and ADD from $0.4288$ to $0.4608$. The effect is substantially stronger spectrally: AD decreases from $0.0098$ to $0.0006$, while ADD increases from $0.7900$ to $0.8628$. These changes agree with the leave-one-out spectral results and show that robustness prevents the compact spectral solution from becoming overly dependent on the exact values assigned to discarded coefficients.
\paragraph{Overall interpretation.}
The two ablations provide complementary evidence about the Min-CAM objective. Cross-entropy consistently improves preservation of the target prediction, while activation matching contributes evidence that is more strongly tied to the classifier's internal decision process, as reflected by the reduction in ADD when it is removed. The area loss is the dominant compactness mechanism and produces the largest change in both spatial and spectral explanations. Robustness is particularly important in the spectral domain, where it substantially improves both retained-evidence fidelity and deletion behavior. Binarization provides a smaller but generally positive contribution to discrete evidence selection, while spatial TV primarily controls the organization and extent of the spatial support.

KL divergence produces comparatively modest improvements under the reported top-1-oriented metrics, but its role is different from that of cross-entropy. While CE explicitly encourages preservation of the target-class prediction, KL divergence matches the complete output distribution of the explanation to that of the original image. Consequently, KL may provide limited additional benefit when the objective and evaluation are dominated by maximizing confidence in a single top-1 class, and in some cases this distributional constraint can compete with further increasing the top-1 confidence. However, preserving the full predictive distribution can be important when the classifier assigns meaningful probability mass to multiple classes, for example when an image contains multiple plausible semantic cues or visually related categories. In such cases, KL helps retain information about the broader model response rather than reducing fidelity to the target class alone. 

Overall, the complete objective should therefore be viewed as balancing complementary properties---internal behavior preservation, target-class fidelity, distributional consistency, compactness, and robustness---rather than optimizing a single explanation metric.

\newpage
\section{Visual Analysis of Evidence Minimality}
\label{sec:appendix_minimality}

\begin{figure*}[t]
    \centering
    \includegraphics[width=\textwidth]{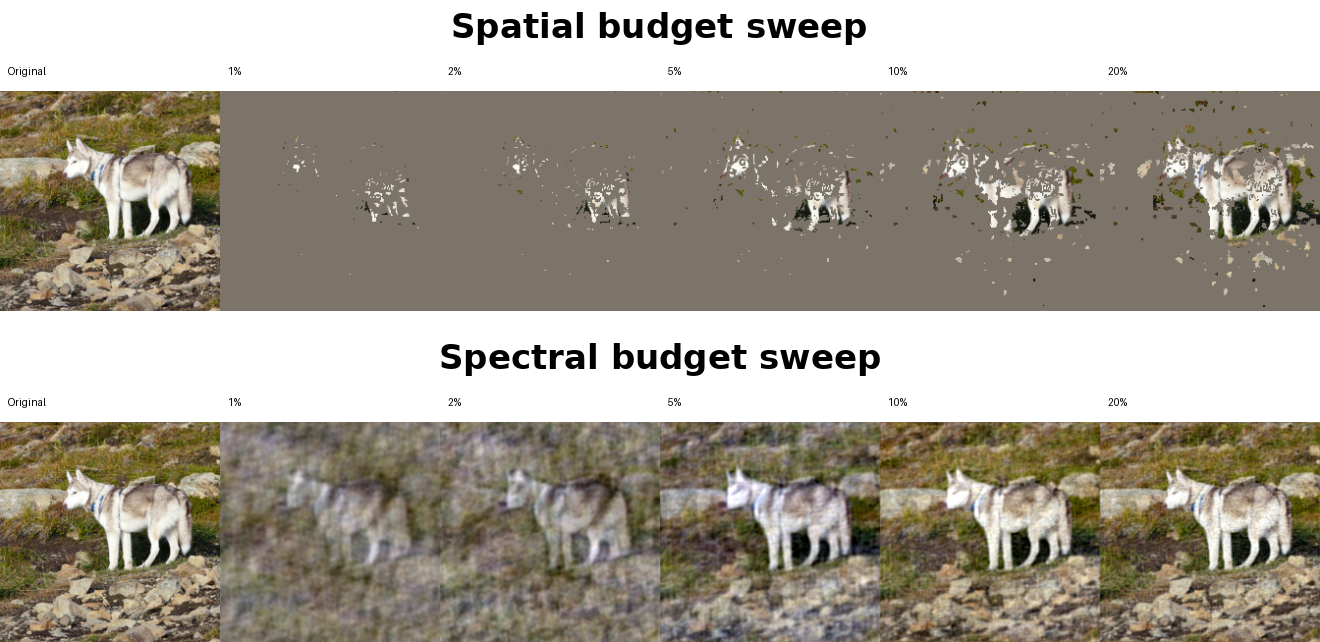}
    \caption{\textbf{Spatial and spectral evidence budget sweeps for a representative ImageNet example.}}
    \label{fig:minimality_budget_sweep}
\end{figure*}

To further examine the minimality of the recovered explanations, we perform a post-hoc budget sweep in which only the top-ranked fraction of the evidence selected by Min-CAM is retained. Figure~\ref{fig:minimality_budget_sweep} illustrates this analysis for a representative ImageNet example using spatial and spectral explanations at budgets of $1\%$, $2\%$, $5\%$, $10\%$, and $20\%$. Importantly, the masks are not re-optimized at each budget; instead, progressively larger subsets of the evidence identified by the optimized Min-CAM explanation are revealed. The sweep therefore visualizes how the classifier-relevant information is distributed within the learned explanation.

The spatial sweep shows that the most informative evidence is highly concentrated. At budgets as small as $1\%$--$2\%$, only a sparse collection of image pixels is retained, primarily around discriminative parts of the object. As the budget increases to $5\%$ and $10\%$, the object becomes increasingly recognizable, while substantial portions of the background remain suppressed. Even at $20\%$, the retained evidence remains considerably more selective than the original image. This behavior supports the quantitative minimality results in the main paper, showing that the classifier decision can be sustained by a small subset of spatial evidence rather than requiring the complete object appearance.

The spectral sweep exhibits a complementary behavior. Even at a $1\%$ spectral budget, coarse object structure and scene appearance are already recovered, and the reconstruction becomes rapidly more recognizable between $2\%$ and $5\%$. Increasing the budget primarily restores progressively finer visual detail, with the $10\%$ and $20\%$ reconstructions approaching the appearance of the original image. This indicates that a small fraction of spectral coefficients captures a large portion of the decision-relevant global structure, whereas additional coefficients increasingly contribute finer spatial detail.

Taken together, the two sweeps illustrate that minimal sufficient evidence has different manifestations across representations. Spatial Min-CAM concentrates evidence into a sparse set of localized pixels, whereas Spectral Min-CAM compresses the decision-relevant signal into a small subset of frequency components that can already reconstruct coarse global structure at very small budgets. These observations complement the quantitative budget-sweep results reported in the main paper and provide visual evidence that the learned explanations operate in a compact sufficient regime rather than simply reproducing the full input.

\newpage

\begin{figure*}[t]
    \centering

    \begin{subfigure}{\textwidth}
        \centering
        \includegraphics[width=\textwidth]
        {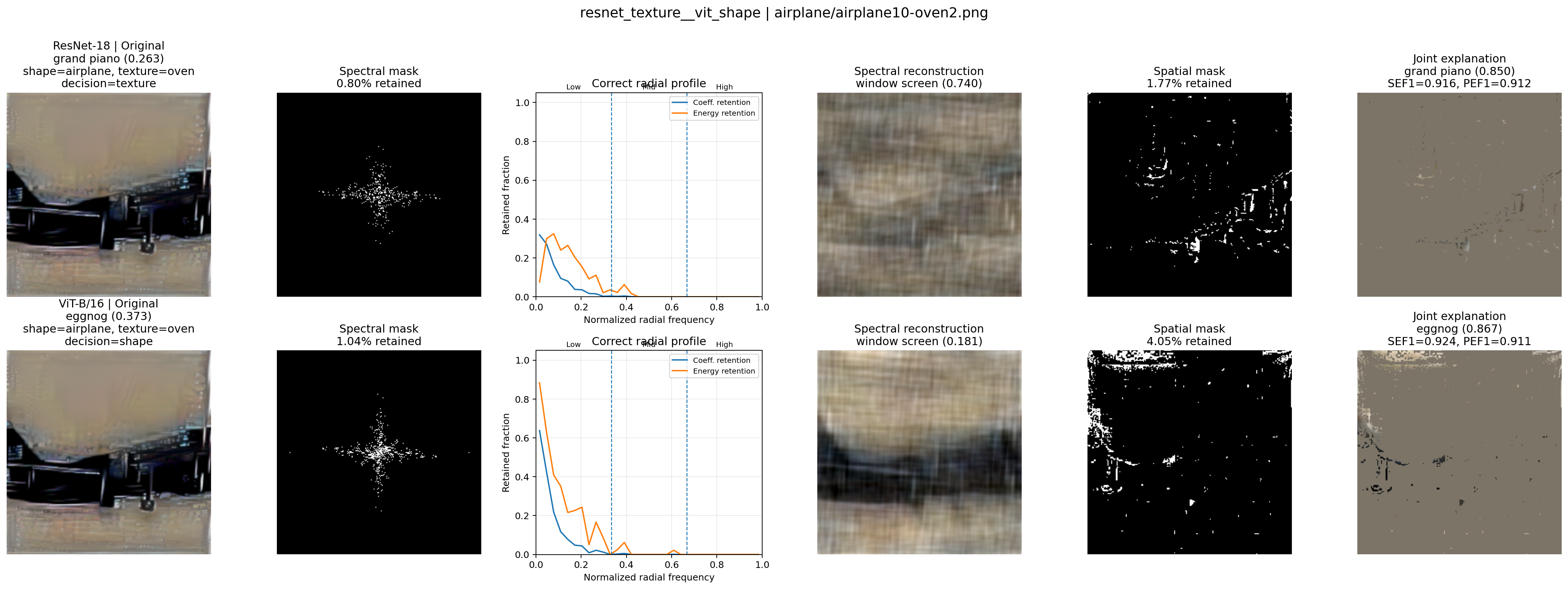}
        \caption{\textbf{Airplane--oven cue conflict.}
        ResNet-18 follows the texture cue, while ViT-B/16 follows the shape cue.
        The joint explanations remain compact for both models, retaining
        $0.80\%/1.77\%$ spectral/spatial evidence for ResNet-18 and
        $1.04\%/4.05\%$ for ViT-B/16.}
        \label{fig:cue_conflict_airplane}
    \end{subfigure}

    \vspace{0.8em}

    \begin{subfigure}{\textwidth}
        \centering
        \includegraphics[width=\textwidth]
        {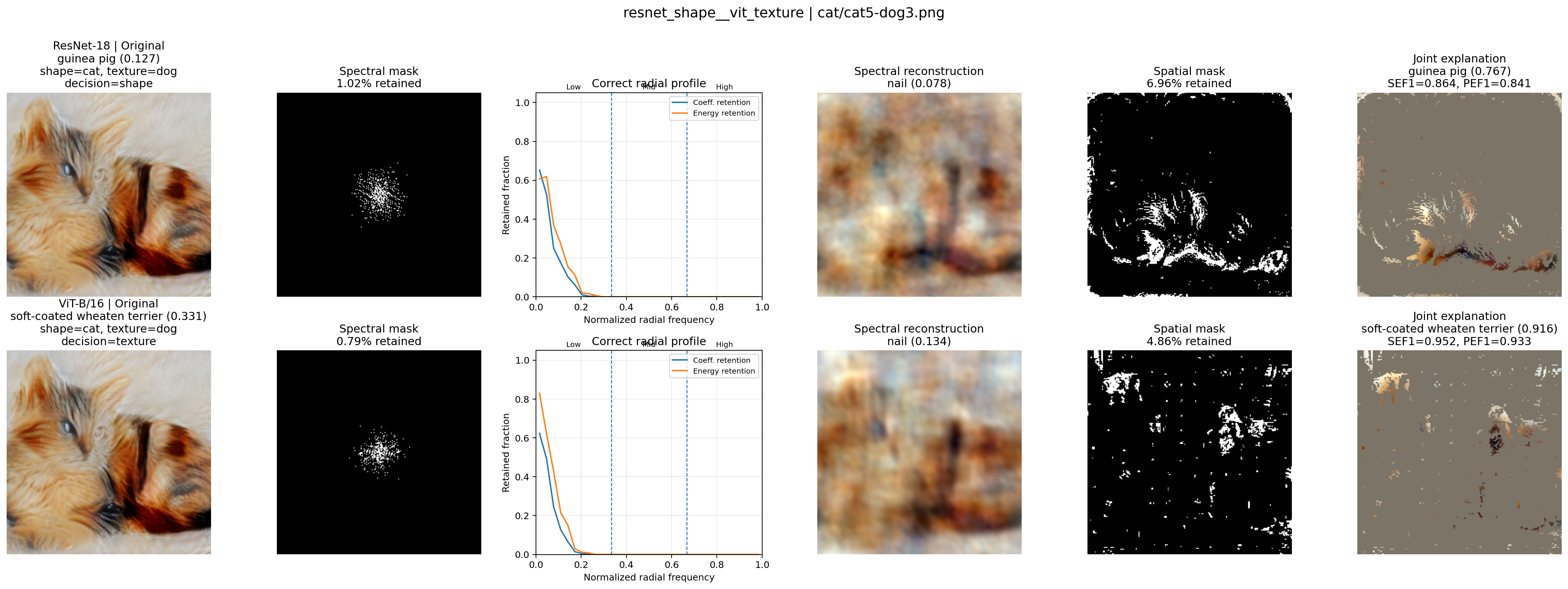}
        \caption{\textbf{Cat--dog cue conflict.}
        Here the preference reverses: ResNet-18 follows the shape cue, while
        ViT-B/16 follows the texture cue. ResNet-18 retains
        $1.02\%/6.96\%$ spectral/spatial evidence, whereas ViT-B/16 retains
        $0.79\%/4.86\%$.}
        \label{fig:cue_conflict_cat}
    \end{subfigure}

    \caption{\textbf{Joint spectral--spatial Min-CAM explanations for representative shape--texture cue-conflict images.}
    }
    \label{fig:cue_conflict_examples}
\end{figure*}
\section{Qualitative Analysis of Shape--Texture Cue Conflicts}
\label{sec:appendix_shape_texture}

We further visualize the joint spectral--spatial Min-CAM explanations on shape--texture cue-conflict images. These examples provide a controlled setting in which the global shape of one ImageNet category is combined with the texture of another. Figure~\ref{fig:cue_conflict_examples} shows two representative cases in which ResNet-18 and ViT-B/16 respond differently to the competing cues. For each architecture, we visualize the spectral mask, its frequency profile, the spectral reconstruction, the spatial mask, and the final joint explanation.

In the \emph{airplane--oven} example (Fig.~\ref{fig:cue_conflict_airplane}), ResNet-18 follows the texture cue whereas ViT-B/16 follows the shape cue. Despite these different decisions, both models require only a small amount of evidence. ResNet-18 retains $0.80\%$ of spectral coefficients and $1.77\%$ of spatial pixels, achieving SEF1=$0.916$ and PEF1=$0.912$. ViT-B/16 retains $1.04\%$ of spectral coefficients and $4.05\%$ of spatial evidence, with SEF1=$0.924$ and PEF1=$0.911$. The corresponding frequency profiles are strongly concentrated toward the lower-frequency region, while the spatial masks preserve sparse and localized image structures.

The \emph{cat--dog} example (Fig.~\ref{fig:cue_conflict_cat}) exhibits the opposite architecture-level preference: ResNet-18 follows the shape cue, whereas ViT-B/16 follows the texture cue. ResNet-18 retains $1.02\%$ of the spectral coefficients and $6.96\%$ of the spatial pixels, yielding SEF1=$0.864$ and PEF1=$0.841$. ViT-B/16 requires only $0.79\%$ spectral and $4.86\%$ spatial evidence while achieving SEF1=$0.952$ and PEF1=$0.933$. Again, the selected spectral support is dominated by relatively low radial frequencies, while the spatial explanations retain only a small subset of the original image.

These examples reinforce two observations from the aggregate cue-conflict analysis. First, sufficient evidence remains highly compressed in both the spatial and spectral representations even when shape and texture provide competing signals. Second, the evidence selected by Min-CAM is architecture- and image-dependent: neither model exhibits a fixed preference for one cue across all examples. Instead, different architectures can preserve different subsets of spatial and spectral information while maintaining their respective decisions. The radial profiles further indicate that the retained spectral evidence is concentrated toward lower frequencies in both architectures, suggesting that coarse structural information remains important.

In some cases, the sufficient evidence is concentrated around localized object parts, whereas in others it is distributed across a broader set of discriminative structures. This variation reflects the fact that Min-CAM does not impose a predefined notion of shape or texture evidence; rather, it recovers the subset of observed information that is sufficient for the frozen model's own prediction. The joint formulation therefore provides a diagnostic view of \emph{which evidence is sufficient for a particular model on a particular input}, how that evidence is distributed across spatial and spectral representations, and how these dependencies change under cue conflict.

\begin{figure*}[t]
    \centering
    \includegraphics[width=\textwidth]{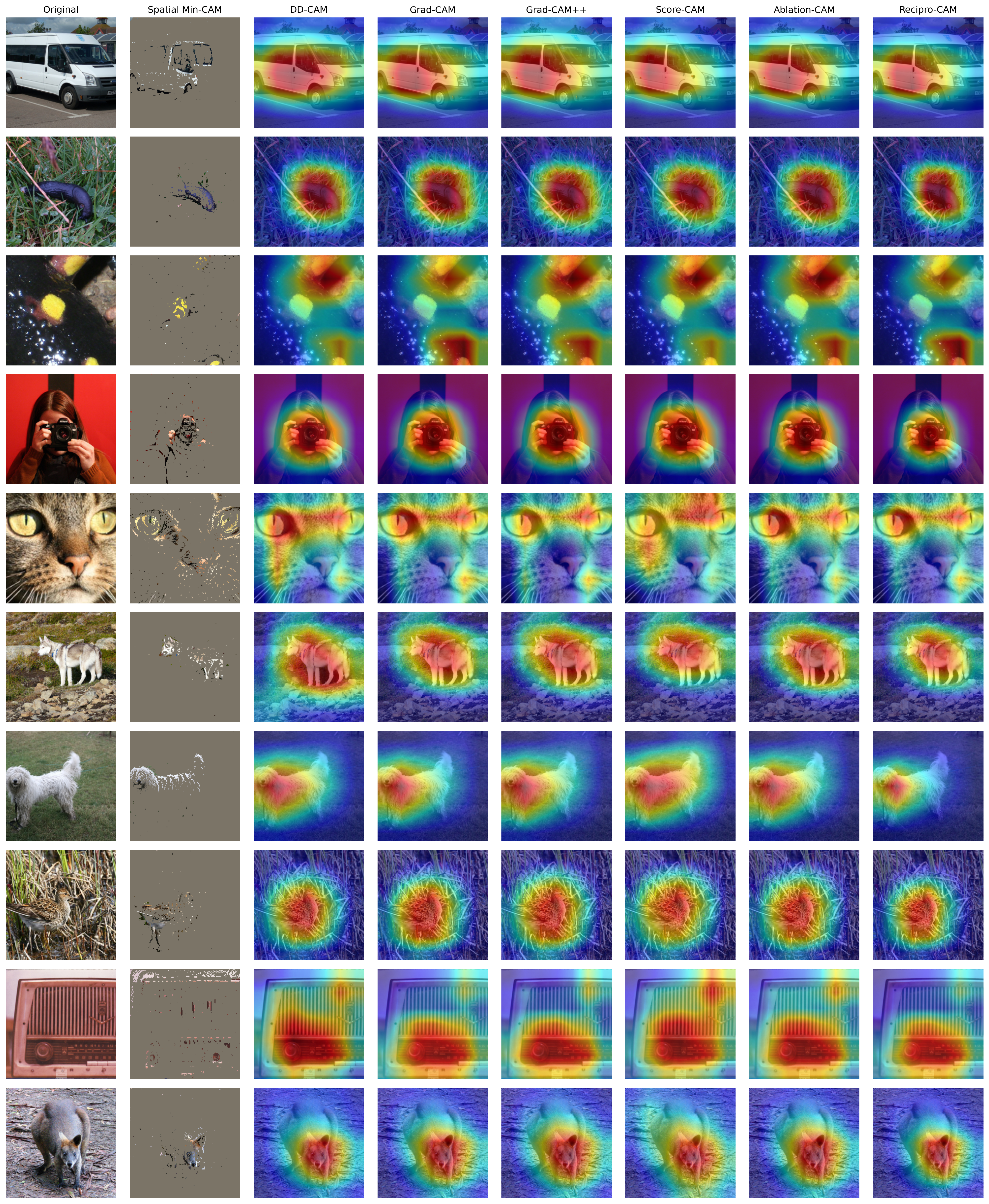}
    \caption{\textbf{Qualitative comparison of spatial explanations on ImageNet using ResNet-18.}
    Each row corresponds to one input image, and all methods explain the same top-1 model prediction.
    Spatial Min-CAM identifies a sparse sufficient subset of the input, whereas DD-CAM and conventional CAM methods generally produce broader relevance maps.
    Across these ten examples, Spatial Min-CAM retains only $3.88\%$ of pixels on average, with retained fractions ranging from $2.06\%$ to $7.73\%$.}
    \label{fig:qualitative_spatial}
\end{figure*}

\newpage
\section{Qualitative Comparison of Spatial Explanations}
\label{sec:qualitative_spatial}

Figure~\ref{fig:qualitative_spatial} provides a qualitative comparison between Spatial Min-CAM and representative post-hoc explanation methods on ten ImageNet validation images using ResNet-18. For every image, all methods explain the same top-1 model prediction. We compare Spatial Min-CAM with DD-CAM, Grad-CAM, Grad-CAM++, Score-CAM, Ablation-CAM, and Recipro-CAM.

A clear distinction is visible between Min-CAM and conventional activation-based explanations. The CAM-based methods generally produce spatially smooth importance maps covering substantial portions of the predicted object and, in several cases, nearby contextual regions. DD-CAM is similarly more spatially diffuse in these examples. In contrast, Spatial Min-CAM identifies a substantially smaller set of input pixels that is sufficient to preserve the classifier response. The resulting explanations are sparse and should be interpreted as \emph{minimal sufficient evidence}, rather than as dense localization maps.

This behavior is consistent across visually diverse categories. For the \emph{minibus} image, Min-CAM retains only $3.98\%$ of the pixels while preserving a PEF1 of $0.9421$, concentrating primarily on distinctive parts of the vehicle. For the \emph{slug} example, the retained evidence decreases further to $2.81\%$, with a PEF1 of $0.9825$. Similarly, only $2.06\%$ of the image is retained for the \emph{European fire salamander}, whereas the conventional CAM methods highlight a substantially broader region around the animal.

The same pattern is observed for object-centric examples such as the \emph{reflex camera}, \emph{Komondor}, \emph{red-backed sandpiper}, \emph{radio}, and \emph{wallaby}, for which Min-CAM retains $3.84\%$, $3.80\%$, $3.68\%$, $5.15\%$, and $2.79\%$ of the input pixels, respectively. The \emph{tabby} image requires the largest retained region among the ten examples, at $7.73\%$, suggesting that the amount of sufficient evidence is image dependent. This variation is expected: different predictions may require evidence distributed across multiple object parts or spatial locations.

Across all ten examples, Spatial Min-CAM retains only \textbf{$3.88\%$ of the input pixels on average}, with retained fractions ranging from \textbf{$2.06\%$ to $7.73\%$}. Importantly, this compactness is obtained while maintaining high prediction fidelity for most examples. The qualitative comparison therefore complements the aggregate quantitative results: whereas existing CAM methods provide broad relevance or localization maps, Min-CAM explicitly searches for the smallest input-supported spatial evidence sufficient to reproduce the classifier's decision.

These visualizations also emphasize that the different explanation families answer related but distinct questions. A broad CAM response can indicate regions correlated with the predicted class, while Min-CAM asks which subset of the observed image is sufficient for the frozen classifier to maintain its decision. Consequently, the substantially sparser Min-CAM explanations should not be interpreted as incomplete versions of CAM heatmaps; rather, they reflect the different objective of minimal sufficiency.

\end{document}